\documentclass{article}

\usepackage{arxiv}

\usepackage[utf8]{inputenc}
\usepackage[T1]{fontenc}
\usepackage{amsmath}
\usepackage{amsfonts}
\usepackage{url}
\usepackage{booktabs}
\usepackage{nicefrac}
\usepackage{microtype}
\usepackage{graphicx}
\usepackage{caption}
\usepackage[numbers, square, sort&compress]{natbib}
\usepackage{amsthm}
\usepackage{tabularx}
\usepackage{xurl}
\usepackage{etoolbox}

\usepackage{hyperref}
\usepackage{doi}
\usepackage[capitalise,noabbrev]{cleveref}

\theoremstyle{definition}
\newtheorem{definition}{Definition}
\theoremstyle{plain}
\newtheorem{proposition}{Proposition}

\DeclareMathOperator{\softmax}{softmax}
\newcommand{\E}{\mathbb{E}}
\newcommand{\Prob}{\mathbb{P}}
\newcommand{\R}{\mathbb{R}}
\newcommand{\vz}{\mathbf{z}}
\newcommand{\vq}{\mathbf{q}}
\newcommand{\vp}{\mathbf{p}}
\newcommand{\vt}{\mathbf{t}}
\newcommand{\ERR}{\textsf{ERR}}
\newcommand{\NOT}{\textsf{NOT}}

\makeatletter
\patchcmd{\@maketitle}{\LARGE\sc}{\LARGE\bfseries}{}{\errmessage{Title style patch failed}}
\makeatother

\title{When Can You Trust a Jev Probability?\\ Typed Decision Models as Measurements}
\date{}

\usepackage{authblk}

\author[1,3,4]{Rafet Sifa\thanks{\texttt{rafet.sifa@iais.fraunhofer.de}}}
\author[1,2,4]{Rajkumar Ramamurthy}
\author[1,4]{Tobias Deu{\ss}er}
\author[3,4]{David Berghaus}

\affil[1]{University of Bonn, Bonn, Germany}
\affil[2]{Accura AI Labs, D\"usseldorf, Germany}
\affil[3]{Fraunhofer IAIS, Sankt Augustin, Germany}
\affil[4]{Lamarr-Institute for Machine Learning and Artificial Intelligence, Bonn, Germany}

\renewcommand{\headeright}{}
\renewcommand{\undertitle}{}
\renewcommand{\shorttitle}{When Can You Trust a Jev Probability? Typed Decision Models as Measurements}

\hypersetup{
pdftitle={When Can You Trust a Jev Probability? Typed Decision Models as Measurements},
pdfsubject={cs.LG, cs.CL},
pdfauthor={Rafet Sifa, Rajkumar Ramamurthy, Tobias Deu{\ss}er, David Berghaus},
pdfkeywords={Typed Decision Models, Probabilistic Semantic Predicates, Calibration, Discrimination, Proper Scoring Rules, Reinforcement Learning, Quantification, Semantic Measurement},
}

\begin{document}
\maketitle
\setcounter{footnote}{0}
\suppressfloats[t]
\begin{abstract}
Typed decision models such as Jev answer a question about an input with a probability for each declared answer instead of text. Asked of every record in a collection, such a question becomes a probabilistic semantic predicate whose mean estimates how often a concept holds, provided it is calibrated on that collection. Many of the current models obtain the probabilities by restricting the next-token distribution of a language model to the declared answers. The reliability of these probabilities therefore depends on training and on the inputs. We study which objectives for supervised fine-tuning and reinforcement learning yield calibrated probabilities. Cross-entropy training grows overconfident as it fits the labels, and rewarding only correct answers puts all probability on one answer. Temperature scaling largely fixes calibration in both cases, but after the correctness reward, the confidence no longer separates right from wrong answers. A Brier-score term in the reward keeps most of this separation. Experiments confirm these findings. They also show that models trained with a single label per example are hardly less confident on inputs on which human annotators disagree than on clear ones, and that Jev and other decision models stay confident when the evidence is removed from the input. We conclude with requirements for using typed decisions as measurements and a list of open problems.
\end{abstract}

\keywords{Typed Decision Models \and Probabilistic Semantic Predicates \and Calibration \and Discrimination \and Proper Scoring Rules \and Reinforcement Learning \and Quantification \and Semantic Measurement}

\section{Introduction}
\label{sec:intro}
Software that uses a language model to make a decision typically requests text and converts it back into a decision. The output is parsed, validated against a schema and regenerated when the validation fails, and a threshold that the text itself does not supply has to be chosen. In September 2026, TypeSafe AI released Jev~\cite{typesafe2026blog,typesafe2026docs}, which it calls a System One model and which removes these steps. A request consists of a state, either a string or a JSON object, and a set of typed questions. For each question, the model returns a probability distribution over the answers declared by the caller and generates no text. Requests are therefore fast and inexpensive, and in a zero-shot evaluation on 37 public data sets, Jev was more accurate than two open-weight language models on most of them~\cite{deusser2026jevbench}.

At a cost of a fraction of a cent per decision, a probabilistic judgment about the meaning of a text becomes a value on which ordinary code can branch, and the same question can be posed for every record of a large collection. A translation provider, for instance, could ask for each delivered sentence whether the translation changes the meaning of the source, and estimate its rate of critical errors as the mean of the returned probabilities. This estimate is correct in expectation if the probabilities are calibrated, that is, if about 20\% of the translations assigned a probability of $0.2$ for a critical error indeed contain one. Accuracy on individual sentences does not ensure this property, and a model that classifies most sentences correctly can still misestimate the rate. We refer to a typed question that is applied in this way to every record of a collection as a \emph{probabilistic semantic predicate}.

Within days of the release of Jev, open-source developers offered the same interface on top of open models~\cite{lee2026semif,nandhakishor2026laya}, and large technology companies followed within weeks~\cite{cloudflare2026clef,aws2026decider,openai2026decisions}. Most of these systems rely on a mechanism with a long history, the restriction of the next-token distribution of a language model to a set of answer tokens~\cite{schick2021pet,liu2023geval,sparrenberg2025quant,chopra2025howsmall}. Reported results on their calibration are mixed~\cite{deusser2026jevbench}, and the first independent studies find systematic biases in the decisions themselves~\cite{sun2026typesafe,azizi2026labels,gao2026ordinal}.

In this paper, we describe what the probability returned by a typed decision model represents, relate the underlying mechanism to earlier work, and analyze which training objectives can make the probability calibrated. We argue that the probability can serve as a measurement only if it is calibrated on the collection to which it is applied. The new interface does not by itself make the probability calibrated, since the probability is read in the same way as in earlier work. The calibration of such models depends on how they were trained and on how closely the inputs resemble their training data. The contributions of this paper are as follows:
\begin{itemize}
\item A common formalism that defines the restricted readout as the next-token distribution conditioned on the declared answer set and states the condition under which its average over a collection estimates how often a concept holds (Section~\ref{sec:formal}).
\item A review of related work that identifies which components of typed decision models predate Jev, from label-token readouts and their known biases to calibration-oriented training, and which are new (Section~\ref{sec:related}).
\item An analysis of calibration-oriented training in terms of proper scoring rules and policy gradients, for full labels, bandit feedback and sequences of decisions with delayed feedback, including the limits of what a training objective and a fitted temperature can correct (Section~\ref{sec:training}).
\item Experiments that test these statements for single decisions. A correctness reward collapses the readout, and a fitted temperature largely restores its calibration but not its discrimination. Trained on single labels, the readout is hardly less certain on contested inputs than on clear ones, and its mean then misestimates the share of each answer among the votes of the annotators by as much as a uniform distribution. Released decision models, moreover, remain confident when the evidence is removed from the input (Section~\ref{sec:experiments}).
\item Requirements for using typed decisions as probabilistic semantic predicates that follow from these experiments, with applications in data mining and medicine and the problems that arise once a semantic variable is cheap to create (Section~\ref{sec:predicates}), followed by a list of open problems (Section~\ref{sec:open}).
\end{itemize}

\section{Setting the stage: A Common Formalism}
\label{sec:formal}
\subsection{Notation}
\noindent We consider vectors as bold lower-case column vectors and matrices bold upper-case. For a given matrix $\mathbf{B}$, $\mathbf{b}_i$ denotes its $i$-th column, $\mathbf{b}_{j:}$ its $j$-th row written as a column vector and $b_{ij}$ an entry. $\mathbf{1}$ is the vector of ones and $\mathbf{I}$ is the identity matrix. Functions such as $\log$ and $\exp$ are applied elementwise to vectors and we define the softmax function as
\[
\softmax(\vz)
=
\frac{\exp(\vz)}
     {\mathbf{1}^{T}\exp(\vz)}.
\]

We define a state $x$ as a string or JSON object; in data processing, a state is typically one record of a collection. We further define a \textit{typed question} as
$
Q=(\tau,\mathrm{instr},\mathcal{O}),
$
with the type $
\tau\in\{\text{choice},\text{score},\text{noul}\},
$
instructions $\mathrm{instr}$ and a declared answer set $\mathcal{O}=\{o_0,\ldots,o_{K-1}\}$ with answer-set indices running from $0$ to $K-1$. A Choice question selects one of $K$ unordered answers, such as the topic of a text, a Score question selects one of $K$ ordered levels, such as the severity of a complaint, and a Noul question answers no or yes.
The standard simplex is
$
\Delta^{K-1}
=
\left\{
\vq\in\R^K:
\vq\ge\mathbf{0},
\ \mathbf{1}^{T}\vq=1
\right\}.
$
The binary primitive is the special case $K=2$. A Noul question has the answer set
$\mathcal{O}=\{o_0,o_1\}=\{\text{no},\text{yes}\}$, its simplex
$\Delta^{1}=\{(q_0,q_1): q_0,q_1\ge 0,\ q_0+q_1=1\}$ is a line segment, and
its distribution is described by the single number
$q_{\text{yes}}=q_1=1-q_0\in[0,1]$.
With $\delta_{ij}$ indicating the Kronecker delta, for class $j$, let
$
\mathbf{v}_j
=
[\delta_{0j},\ldots,\delta_{K-1,j}]^{T}
$
denote the corresponding simplex vertex (i.e. as its one-hot
representation). A \textit{decision head} maps
$(x,Q)$ to a typed distribution
\[
\vq(x,Q)\in\Delta^{K-1}.
\]
The realized outcome may be written either as its class index $Y\in\{0,\ldots,K-1\}$ or equivalently as the one-hot target $\mathbf v_Y$. When supervision itself is probabilistic, for example because of annotator disagreement or teacher probabilities, we instead write the target as a general distribution
$\vt\in\Delta^{K-1}$.

\subsection{The restricted readout}

\noindent
In our formalism, the primary object of a typed decision is not the final hard answer but a probability distribution over the declared answer set. Section~\ref{sec:related} reviews earlier work that uses this object.

We now give a common abstraction. A language model produces scores over its full vocabulary, while a typed question declares only a finite set of admissible answers. The restricted readout selects the corresponding decision logits and converts them into a categorical distribution over those declared answers.

\begin{definition}[Restricted readout, following
\citet{sparrenberg2025quant}]
\label{def:readout}
Let $\vz\in\R^V$ be the last-position logits of a language model over a
vocabulary of size $V$, and let
$S=\{t_0,\ldots,t_{K-1}\}$ be an injective assignment of one
vocabulary token to each declared answer. For temperature $T>0$,
write
\[
\mathbf z_S
=
[z_{t_0},\ldots,z_{t_{K-1}}]^T
\in\R^K
\]
for the corresponding decision logits. The \emph{restricted readout}
is
\begin{equation}
\vq
=
\softmax(\mathbf z_S/T),
\label{eq:readout}
\end{equation}
or, equivalently,
\begin{equation}
q_j
=
\frac{\exp(z_{t_j}/T)}
     {\sum_{k=0}^{K-1}\exp(z_{t_k}/T)}.
\label{eq:readout-component}
\end{equation}
The vector $\vq\in\Delta^{K-1}$ is the model-implied categorical distribution over the declared answer set.
\end{definition}

The distribution $\vq$ depends only on the $K$ decision logits. It describes how the model weighs the declared answers against each other, and every typed decision is derived from it. Normalizing the logits does not make $\vq$ calibrated; calibration is treated in Section~\ref{sec:calibration}.

Renormalization discards how much probability the unrestricted language model assigned to the declared answer set. We retain this information in a separate diagnostic.

\begin{definition}[Allowed-set and leakage mass]
\label{def:allowed-mass}
Let
\[
p_v
=
\frac{\exp(z_v/T)}
     {\sum_{u=1}^{V}\exp(z_u/T)}
\]
be the temperature-adjusted unrestricted next-token distribution.
Define
\[
Z
=
\sum_{j=0}^{K-1}p_{t_j},
\qquad
L
=
1-Z.
\]
We call $Z$ the \emph{allowed-set mass} and $L$ the
\emph{leakage mass}.
\end{definition}

The quantities $Z$ and $L$ characterize how much probability mass the unrestricted language model assigns to the declared answer set and to its complement, respectively. Two full-vocabulary distributions may assign different total mass $Z$ to the declared answers while inducing the same restricted distribution $\vq$. Equivalently,
\[
p_{t_j}=Zq_j.
\]
Thus $\vq$ preserves the relative distribution of probability mass within the declared answer set, whereas $Z$ records the total unrestricted probability mass assigned to that set. For an ordered answer set, the same distribution $\vq$ can additionally be mapped to a scalar by taking the expectation of its level index. This is a task-specific functional of the readout rather than part of the readout itself.

\begin{definition}[Normalized expected level]
\label{def:expected-level}
For an ordered answer set with $K\ge 2$, let
\[
\boldsymbol{\ell}
=
[0,1,\ldots,K-1]^T.
\]
Define the expected level
\[
s(\vq)
=
\boldsymbol{\ell}^T\vq
=
\sum_{j=0}^{K-1}j q_j,
\]
and its normalized form
\[
\bar y
=
\frac{s(\vq)}{K-1}
\in[0,1].
\]
\end{definition}

\noindent\textit{Example.} A typed question asks for the severity of a complaint with the ordered answers none, mild, moderate and severe, that is, levels $0$ to $3$. If the language model assigns their tokens the probabilities $(0.05,0.15,0.30,0.10)$, the allowed-set mass is $Z=0.60$ and the leakage mass $L=0.40$. Renormalizing over the declared answers gives $\vq=(0.083,0.250,0.500,0.167)^T$. The hard decision is level~$2$ (moderate), whereas the expected level is $s(\vq)\approx1.75$ and its normalized form $\bar y\approx0.58$. The same distribution thus yields both a hard decision and a continuous ordinal summary, while $Z$ records how much probability the language model placed on the declared answers.

\begin{proposition}[Restricted readout as conditional renormalization]
\label{prop:readout}
Let $p_v$ be the temperature-adjusted unrestricted next-token
distribution from Definition~\ref{def:allowed-mass}, and let
\[
Z=\sum_{k=0}^{K-1}p_{t_k}.
\]
Then, for every declared answer token $t_j$,
\begin{equation}
q_j
=
\frac{p_{t_j}}{Z}.
\label{eq:conditional-renormalization}
\end{equation}
Consequently,
\begin{equation}
\vq
=
\softmax(\mathbf z_S/T),
\end{equation}
and, writing $\Prob_{\theta,T}$ for the temperature-adjusted
next-token distribution,
\begin{equation}
q_j
=
\Prob_{\theta,T}
\bigl(
\text{next token}=t_j
\mid
\text{prompt},\
\text{next token}\in S
\bigr).
\label{eq:conditional-interpretation}
\end{equation}
Thus the restricted readout is exactly the unrestricted next-token distribution conditioned on the event that the next token belongs to the declared answer set.
\end{proposition}

\begin{proof}
By Definition~\ref{def:allowed-mass},
\begin{align*}
    \frac{p_{t_j}}{Z}&=
\frac{
\exp(z_{t_j}/T)\big/\sum_{u=1}^{V}\exp(z_u/T)
}{
\sum_k\exp(z_{t_k}/T)\big/\sum_{u=1}^{V}\exp(z_u/T)
}\\
                    &=
\frac{\exp(z_{t_j}/T)}
     {\sum_k\exp(z_{t_k}/T)}\\
                    &=
q_j,
\end{align*}
because the full-vocabulary normalization factor cancels. This proves the restricted-softmax identity. For the conditional interpretation, let
\[
A_j=\{\text{next token}=t_j\},\qquad
B=\{\text{next token}\in S\}.
\]
Since $A_j\subseteq B$,
\begin{align*}
\Prob_{\theta,T}(A_j\mid B)
&=
\frac{\Prob_{\theta,T}(A_j)}
     {\Prob_{\theta,T}(B)}\\
&=
\frac{p_{t_j}}
     {\sum_k p_{t_k}}
=
q_j.\qedhere
\end{align*}
\end{proof}

\subsection{Probabilistic semantic predicates as measurements}
\label{sec:semantic-measurements}

\noindent
Applied to many records, the same typed question yields one distribution per record, which can be treated as a numerical feature for downstream analysis. The simplest case is a binary Noul
question, whose positive-answer probability defines a \emph{probabilistic semantic predicate}.

\begin{definition}[Probabilistic semantic predicate]
\label{def:semtable}
Let $C$ denote a semantic criterion expressed by a fixed
Noul question
\[
Q_C =
(\text{noul},\mathrm{instr}_C,
\{\text{no},\text{yes}\}).
\]
For a fixed model version and fixed inference settings, namely the prompt template, the answer tokens and the temperature, define
\begin{equation}
\phi_C(x)
=
q_{\text{yes}}(x,Q_C)
\in[0,1].
\label{eq:semantic-predicate}
\end{equation}
For an indexed collection of states
$D=(x_1,\ldots,x_n)$, for example the records of a table, the values
\[
\boldsymbol{\phi}_C(D)
=
[\phi_C(x_1),\ldots,\phi_C(x_n)]^T
\]
form a numerical semantic variable.
\end{definition}
For example, the critical error detection task~\cite{chopra2025howsmall,chopra2026ecir} asks whether a translation changes the meaning of its source and when we express it as a Noul question, the task yields a numerical probability for each translation pair rather than only a hard error label. The construction is not limited to binary questions. For a categorical Choice question, the distribution $\vq(x,Q)$ provides one probability per declared answer, yielding a vector of related semantic variables. For an ordered Score question, the expected level $s(\vq)$ of Definition~\ref{def:expected-level} provides a numerical summary of a graded semantic property. Returning to our translation example, a Choice question could identify the primary error type, such as an omission, negation error, or entity error, while a separate Score question could assess error severity on an ordered scale.

A numerical variable need not measure the intended semantic property: the typed question may capture a different property than the one of interest~\cite{cronbach1955construct,jacobs2021measurement}. The predictions of the model must therefore be evaluated against appropriate reference evidence, although agreement with reference labels supports measurement validity only to the extent that the labels themselves reflect the intended property. Additionally, since changing the model or question can change the resulting values, each semantic variable should retain information about how it was produced. We refer to this information as its \emph{lineage key}, which records the model version, the question instructions, the answer set and the inference settings of Definition~\ref{def:semtable}, so that a new model version or a revised question is recognized as a new instrument rather than as a new value of the old variable. We next examine when these variables can be aggregated to estimate population-level properties.

\subsection{Aggregation and validity of semantic measurements}
\label{sec:semantic-aggregation}

\noindent
In the translation example of Section~\ref{sec:semantic-measurements}, where $C$ asks whether a translation contains a critical error, we can average the probabilities $\phi_C(x_i)$ of a positive answer over all translations, instead of counting hard labels, and so estimate the share of translations with a critical error as
\begin{equation}
\widehat{\mu}_C
=
\frac{1}{n}\sum_{i=1}^{n}\phi_C(x_i).
\label{eq:semantic-aggregate-binary}
\end{equation}

To understand when this estimate is meaningful, let $X$ denote a randomly drawn record from the target population and let $Y_C\in\{0,1\}$ denote its reference outcome. Since $Y_C$ is binary, its expectation equals the population prevalence $\Prob(Y_C=1)$. If the semantic predicate is calibrated for this population, then
\[
\E[Y_C\mid\phi_C(X)]=\phi_C(X).
\]
By the law of total expectation, we have
\begin{equation}
\begin{aligned}
\Prob(Y_C=1)
&=\E[Y_C]\\
&=\E\!\left[\E[Y_C\mid\phi_C(X)]\right]\\
&=\E[\phi_C(X)].
\end{aligned}
\label{eq:binary-aggregate-validity}
\end{equation}
Thus, under calibration, the population mean of the predicted probabilities equals the prevalence of the reference outcome.

The same principle extends to categorical and ordinal questions. For a fixed question $Q$ with $K$ answers, let $\mathbf r=[r_0,\ldots,r_{K-1}]^T$ assign a numerical value to each answer. If $Y$ is the reference answer, $r_Y$ denotes its assigned value, while $\mathbf r^T\vq(x,Q)$ is the probability-weighted mean predicted by the model. We can therefore define the aggregate
\begin{equation}
\widehat{\mu}_{\mathbf r}
=
\frac{1}{n}\sum_{i=1}^{n}
\mathbf r^T\vq(x_i,Q).
\label{eq:semantic-aggregate-general}
\end{equation}

\begin{proposition}[Aggregation under calibration]
\label{prop:semantic-aggregation}
Suppose that the predicted distribution is calibrated with respect to the reference outcomes in the target population, such that
\begin{equation}
\E[\mathbf v_Y\mid\vq(X,Q)]
=
\vq(X,Q).
\label{eq:semantic-calibration}
\end{equation}
Then, for any fixed numerical support $\mathbf r$,
\begin{equation}
\E[r_Y]
=
\E[\mathbf r^T\vq(X,Q)].
\label{eq:semantic-aggregate-validity}
\end{equation}
Consequently, for independently and identically distributed records from the target population,
$\widehat{\mu}_{\mathbf r}$ is an unbiased and consistent estimator of $\E[r_Y]$.
\end{proposition}

\begin{proof}
Using the one-hot representation $\mathbf v_Y$ of the reference answer, we have $r_Y=\mathbf r^T\mathbf v_Y$. Hence,
\begin{align*}
\E[r_Y]
&=\E[\mathbf r^T\mathbf v_Y]\\
&=\E\!\left[
  \mathbf r^T\E[\mathbf v_Y\mid\vq(X,Q)]
  \right]\\
&=\E[\mathbf r^T\vq(X,Q)],
\end{align*}
where the second equality follows from the law of total expectation and linearity and the last from the calibration assumption. Unbiasedness and consistency of the sample mean follow from linearity of expectation and the law of large numbers.
\end{proof}

The proposition covers all three typed primitives. For Noul, $\mathbf r=(0,1)^T$ recovers the prevalence of the positive answer. For Choice, choosing $\mathbf r=\mathbf v_j$ yields the prevalence of category $j$. For Score, setting $\mathbf r=\boldsymbol{\ell}$ gives the population mean of the coded ordinal levels. Thus the same aggregation principle applies to binary, categorical and graded semantic variables.

Proposition~\ref{prop:semantic-aggregation} does not make every such statistic reliable. Calibration is a sufficient, though not necessary, condition for agreement between the predicted and reference population means. For instance, a model may overestimate the prevalence of a semantic property in one group of records and underestimate it in another, with the errors cancelling in the overall average. Such agreement can be misleading, particularly when the composition of the population changes. A predicate calibrated on translations from one language pair or domain may not remain calibrated when applied to another.

Aggregation is only one use of a semantic variable. A variable can also select records, for example by keeping those whose probability exceeds a threshold. Such uses depend on the ordering of the probabilities rather than on their average: records for which the property holds should receive higher values than records for which it does not. We refer to the first property as calibration and to the second as discrimination. Section~\ref{sec:calibration-temperature} shows that a fitted temperature can largely correct the former but hardly the latter.

\section{Related Work}
\label{sec:related}

\subsection{Decisions read from language-model scores}
Scoring a fixed set of label words at one position predates typed decision models by several years. Pattern-exploiting training~\cite{schick2021pet} maps each class to a verbalizer token and reads class probabilities at a masked position. Large language models answer multiple-choice questions in the same way when each option is labeled with a letter and the probabilities of the letter tokens are compared, which works only if the model binds each letter to its option, as \citet{robinson2023mcsb} show. Entailment models offer a second route: each candidate label becomes a hypothesis that is scored against the input~\cite{yin2019benchmarking}. For graded judgments, G-Eval~\cite{liu2023geval} does not use the rating that the model generates. It averages the possible ratings, weighting each by its probability, so its score is the expected level $s(\vq)$ of Definition~\ref{def:expected-level}. Generative verifiers~\cite{zhang2025genverifiers} use the probability of the token \emph{Yes} as a reward, which is the binary case of the same readout.

Several task-specific studies have used this readout or close variants before (Table~\ref{tab:readout-lineage}). \citet{chopra2026ecir} formulate critical error detection in machine translation as a binary decision over the answer set $\{\ERR,\NOT\}$, where \ERR{} denotes a meaning-altering error and \NOT{} preserved meaning, and answer it by generating one of the two labels and taking a majority vote over several generations. Their on-device study~\cite{chopra2025howsmall} also reads the two answer logits and corrects their class-prior bias with an offset fitted on held-out data. \citet{sparrenberg2025quant} apply a temperature-scaled softmax over predefined decision-token logits, measure how much probability falls outside the allowed tokens, and aggregate ordered levels by their expectation. These studies apply the readout to pretrained or instruction-tuned models, used as they are or after supervised fine-tuning, and mainly evaluate the quality of the resulting decisions. \citet{sparrenberg2025quant} motivate their readout by calibration, but their experiments do not measure whether the probabilities match observed frequencies. Such a match is not guaranteed: next-token probabilities describe which token tends to follow in the training text, not how often an answer is correct, and for models tuned with human feedback they were found to be poorly calibrated~\cite{tian2023justask}.

Earlier applied work outside machine translation also reduced a domain task to a decision over a fixed set of answers~\cite{bell2024compliance}. ALiBERT~\cite{ramamurthy2021alibert} scores the relevance of each pair of a regulatory requirement and a report segment in financial
auditing and recommends the top-ranked segments. VERITAS~\cite{ramamurthy2024veritas} frames hallucination detection as a binary consistency decision, answered either by an encoder classifier or by an instruction-tuned generative judge. Because the judge follows instructions, it can be told to answer with the label alone, and reading the probabilities of the two label tokens then yields the restricted readout of Definition~\ref{def:readout} with $K=2$.

Since the release of Jev, open implementations have made the readout explicit. SemIf~\cite{lee2026semif} applies a softmax to the candidate-answer logits of a frozen model. AnyJev~\cite{zhang2026anyjev} does the same with a pretrained instruction-tuned model and adds two corrections that need no training: it divides out a label prior estimated on unlabeled inputs, and it averages over cyclic rotations of the option list. LLM2Jev~\cite{li2026llm2jev} reads decisions from bracketed numeric identifiers and fine-tunes with a listwise loss. Nimble~\cite{bespoke2026nimble} trains directly on the logits of the allowed candidates, and Laya~\cite{nandhakishor2026laya} replaces the decoder by a bidirectional encoder with a decision head, which can also be looped to add computation~\cite{berghaus2026reload}. Clef by Cloudflare~\cite{cloudflare2026clef} scores all options of a question in parallel after a single pass over the input, and Strands Decider~\cite{aws2026decider} replaces the language-model head with a pointer head that scores the listed options.

\begin{table}[t!]
\centering
\caption{Selected work that reads a decision from the scores of a language model over a declared answer set, or that restricts the policy of a language model to a subset of tokens.}
\label{tab:readout-lineage}
\small
\begin{tabularx}{\linewidth}{@{}lX@{}}
\toprule
\textbf{Work} & \textbf{Relevant mechanism} \\
\midrule
PET~\cite{schick2021pet} & Class probabilities from verbalizer tokens at a masked position. \\
\citet{robinson2023mcsb} & Multiple-choice answers from the probabilities of option letters. \\
G-Eval~\cite{liu2023geval} & Probability-weighted mean over rating tokens. \\
NLPO~\cite{ramamurthy2023rl4lms} & Policy-gradient training of a policy restricted to the top-$p$ tokens of a periodically updated masking policy. \\
\citet{chopra2026ecir} & Binary semantic decision by label generation and majority voting. \\
\citet{chopra2025howsmall} & Direct use of the two answer logits with a held-out logit-bias correction. \\
\citet{sparrenberg2025quant} & Restricted softmax over decision-token logits, leakage check, and expected-level aggregation. \\
SemIf~\cite{lee2026semif} & Restricted softmax over candidate-answer logits of a frozen model. \\
AnyJev~\cite{zhang2026anyjev} & Restricted readout with label-prior division and option-order averaging. \\
Nimble~\cite{bespoke2026nimble} & Restricted readout, trained directly on the allowed candidate logits. \\
\bottomrule
\end{tabularx}
\end{table}

\subsection{Biases and calibration of label-token readouts}
Probabilities obtained this way are not calibrated by construction. In few-shot prompts, probability shifts toward labels that are frequent, recent or common in pretraining. Contextual calibration~\cite{zhao2021calibrate} corrects this by dividing out the probabilities the model assigns to a content-free input, and domain-context calibration~\cite{fei2023labelbias} estimates the bias from random in-domain text instead. Different surface forms of the same answer compete for probability, so the most probable string need not be the most probable answer~\cite{holtzman2021surface}. Models also prefer particular option identifiers and positions in multiple-choice prompts~\cite{zheng2024mcselectors}. Pretrained models can estimate whether their own answers are correct~\cite{kadavath2022know}, but for models fine-tuned with human feedback, the token probabilities of answers were found to be poorly calibrated~\cite{tian2023justask}. The standard post-hoc repairs are temperature scaling and its multiclass generalizations~\cite{guo2017calibration,kull2019dirichlet}. Studies of typed decision models find the same failures. In Jev and in several open models, answers follow the name of an option rather than the definition attached to it~\cite{sun2026typesafe,azizi2026labels}; \citet{azizi2026labels} trace this to how the options are written into the input rather than to the decision head. On ordinal scales, the models studied use only part of the declared levels~\cite{gao2026ordinal}.

\subsection{Constrained generation and semantic operators}
Restricting the readout to declared answers is the one-step case of constrained decoding. Informed decoding~\cite{deusser2023inerd}, proposed for generative named entity recognition, restricts the vocabulary at each step of generation to tokens that are consistent with the input and the output format. General-purpose libraries compile regular expressions and grammars into token masks~\cite{willard2023outlines,zheng2024sglang}. Token masks have also been applied during training: NLPO~\cite{ramamurthy2023rl4lms} restricts the policy of a language model in reinforcement learning to the top-$p$ tokens of a periodically updated masking policy, which reduces the number of actions the policy explores. These methods guarantee that the output follows the specified format, which pipelines for structured extraction otherwise have to check after generation~\cite{berghaus2025invoice}, but they usually return a generated string rather than a distribution over answers. SGLang~\cite{zheng2024sglang} also offers a primitive that selects among a list of options by their probabilities, which comes close to a restricted readout. Semantic operators apply language-model decisions to every record of a table. LOTUS~\cite{patel2024semop,patel2025lotus} defines filters, joins, rankings and aggregations by natural-language criteria, and Palimpzest~\cite{liu2025palimpzest} optimizes pipelines of such operators. In both, an operator returns a hard decision for each record, whereas a probabilistic semantic predicate keeps the probability, so that counts, filters and thresholds can be computed after the query has run. Where LOTUS~\cite{patel2025lotus} uses probabilities, they decide which records a cheaper model handles and which a more expensive one, with accuracy guarantees relative to the expensive model. Estimating how often a property occurs in a collection is studied separately as quantification~\cite{gonzalez2017quantification}. Counting the records that a classifier assigns to a class is biased whenever the classifier errs more often in one direction than in the other~\cite{forman2008quantifying}. Averaging calibrated probabilities instead removes this bias on the population on which the probabilities are calibrated~\cite{bella2010quantification}; this is the estimator of Proposition~\ref{prop:semantic-aggregation}. When the prevalence differs from that of the calibration data, the probabilities themselves have to be adjusted~\cite{saerens2002}.

\subsection{Training for calibrated decisions}
A training loss is called a strictly proper scoring rule~\cite{gneiting2007proper} if its expected value is smallest exactly when the predicted distribution equals the true distribution of the answers, so that a model gains nothing by reporting probabilities that are too high or too low. Cross-entropy and the Brier score~\cite{brier1950} are the standard examples. Accuracy is not, since it is maximized by putting all probability on the most likely answer. Reinforcement learning with such rewards has been used to train reasoning models to state calibrated confidence~\cite{damani2025beyond}. TypeSafe~\cite{typesafe2026blog} calls its training procedure reinforcement learning for calibrated decisions without describing it, and OpenJev-RLCD~\cite{gao2026rlcd} implements a version for models that reason before they answer. Section~\ref{sec:training} discusses when such objectives lead to a different result than supervised training on the same targets.

\subsection{Evaluations}
JevBench~\cite{jevbench2026} evaluates typed decision models and general language models on the same decision tasks. Its score combines accuracy with cost, latency and the quality of the returned probabilities, and part of its test items are kept private to limit overfitting. The typed-decisions data set~\cite{typeddecisions2026} provides training and test cases from four decision workflows. \citet{deusser2026jevbench} test Jev zero-shot on 37 data sets and find its Choice probabilities well calibrated. \citet{rafe2026crash} use Jev to convert police crash narratives into probabilistic crash variables and check the results against independent human labels. \citet{rao2026rubric} compare Jev with LLM judges on rubric panels with human judgments and find that on ordinal criteria the two kinds of judge err alike, agreeing more with each other than with the human labels, and \citet{li2026jevjudge} use its confidence to accept a judgment or to escalate it to a stronger model. An open Jev-style model has been applied to one-pass scam screening on CallScreenBench~\cite{callscreen2026}, and \citet{yang2026code} let Jev evaluate candidate actions while code handles the simulation. \citet{tang2026audit} review early preprints on Jev. They find its clearest gains in latency and cost, and no independent accuracy advantage of the typed readout over comparable readouts of label probabilities.

Reading a decision from the scores of declared answers, correcting the biases of such scores and averaging ratings by their probabilities all predate typed decision models. Few studies, however, have compared the resulting probabilities with observed frequencies or examined how the training objective affects them. Sections~\ref{sec:training} and~\ref{sec:experiments} address these questions.

\section{Training Objectives: What They Can and Cannot Guarantee}
\label{sec:training}

\noindent The appropriate training objective for a typed decision model depends
on the feedback available about its decisions. We distinguish three settings:
full supervision, in which the correct answer is known
(Section~\ref{sec:training-supervised}); bandit feedback, in which only the
correctness of the chosen answer is observed
(Section~\ref{sec:training-bandit}); and delayed feedback, in which the model
makes a sequence of decisions and only the outcome of the task is observed
(Section~\ref{sec:training-sequential}). For each setting, we examine whether
the objective yields calibrated probabilities.
Section~\ref{sec:training-calibration} then discusses the calibration of a
trained model, either after training or as part of the training signal. The
experiments of Section~\ref{sec:experiments} address the first two settings.

\subsection{Training decision models}
\label{sec:training-objectives}

\subsubsection{Supervised learning}
\label{sec:training-supervised}

\noindent When the correct answer $Y_i$ is known for each training example
$(x_i,Q_i)$, the standard objective is the cross-entropy of the readout $\vq$
of Definition~\ref{def:readout},
\begin{equation}
\mathcal{L}_{\mathrm{CE}}(\theta)
=
-\frac{1}{n}\sum_{i=1}^{n}\log q_{Y_i}(x_i,Q_i).
\label{eq:ce-loss}
\end{equation}
For soft targets $\vt_i$, such as annotator votes or teacher probabilities,
the loss becomes $-\frac{1}{n}\sum_i\vt_i^{T}\log\vq(x_i,Q_i)$. Since
cross-entropy is a strictly proper scoring rule (Section~\ref{sec:related}),
its minimizer is calibrated if the training data are unlimited and the labels
reflect the actual uncertainty of the outcomes. Neither condition holds in
practice. A model that fits a finite training set closely becomes
overconfident on new inputs~\cite{guo2017calibration}, and labels from which
ambiguous cases have been removed, or which have been replaced by majority
votes, are more certain than the outcomes they describe; a model trained on
them inherits this certainty. Overconfidence from fitting a finite training
set is commonly corrected after training with a fitted temperature
(Section~\ref{sec:calibration-temperature}). Labels that are more certain than
the outcomes cannot be corrected in this way, since a temperature fitted on
held-out data with the same kind of labels reproduces their certainty; they
require targets that retain the uncertainty, such as the distribution of
annotator votes.

\subsubsection{Contextual bandit feedback}
\label{sec:training-bandit}

\noindent In many deployments, the correct answer is never observed. Only the
consequence of the chosen answer is recorded, for instance whether a routed
request was resolved or whether a suggestion was accepted. Each example then
consists of a question, the answer $a_i$ given by the model and a reward
$r_i\in\{0,1\}$ indicating whether $a_i$ was correct, which constitutes a
contextual bandit problem~\cite{sutton2018reinforcement}. Let $p_j$ denote the
probability that answer $j$ is correct, so that $\vp$ is the distribution a
calibrated readout should report.

The standard approach treats $\vq$ as a policy, samples $a_i\sim\vq$ and
maximizes the expected reward
\begin{equation}
J(\theta)=\E_{a\sim\vq}[r]=\sum_{j}q_j\,p_j
\label{eq:bandit-pg}
\end{equation}
using the REINFORCE~\cite{williams1992} estimator
$(r_i-b)\nabla_\theta\log q_{a_i}$, where the baseline
$b$, for instance the average reward of the other answers sampled for the same
question, reduces the variance of the estimate without changing its
expectation. This objective
improves the decisions but does not yield calibrated probabilities. The reward
measures only whether the chosen answer is correct, not whether the
probability assigned to it matches its chance of being correct. Since $J$ is
linear in $\vq$, moving probability from a less probable to a more probable
answer always increases it, and $J$ is maximized by placing all probability
on the answer with the largest $p_j$, whatever the values of $\vp$. For
$\vp=(0.6,0.3,0.1)$, training drives $\vq$ toward $(1,0,0)$, although the top
answer is incorrect in four of ten cases.

A readout that places all probability on one answer is, moreover, a
stationary point: the gradient of $\log q_a$ vanishes for that answer and no
other answer is sampled, so that training cannot leave it even when the answer
is wrong. An entropy bonus with weight $\lambda$ avoids the collapse but shifts
the optimum to $\softmax(\vp/\lambda)$, so that the probabilities are determined
by $\lambda$ rather than by the probability of being correct. Calibrated
probabilities require a proper score of $\vq$ itself, such as the binary log
loss of the chosen answer with respect to its reward
(Section~\ref{sec:calibration-temperature}), treated as a supervised loss on
the sampled answers without differentiating through the sampling
distribution, and provided that every answer is sampled with nonzero
probability.

In this setting, the answer is sampled from the readout $\vq$ over the
declared answers rather than from the full vocabulary, so that the policy and
the probabilities to be calibrated are the same object. Sampling is needed
only because the correct answer is not observed: the model learns about an
answer only by choosing it, so that every answer must be tried often enough
for its probability to be estimated. When the correct answer is observed, a
reward given by a proper scoring rule has the same gradient as the
corresponding supervised loss, and reinforcement learning offers nothing
beyond supervised training.

\subsubsection{Sequences of decisions with delayed feedback}
\label{sec:training-sequential}

\noindent Within an agent, a typed decision model makes a sequence of
decisions. At step $t$, it receives a state $x_t$, comprising the task, the
current observation and the history of the episode, together with a Choice
question whose answers are the actions admissible in that state. Restricting
the policy to admissible actions has a counterpart in reinforcement learning
for text generation, where NLPO~\cite{ramamurthy2023rl4lms} masks the tokens
outside the top-$p$ set of a periodically updated masking policy to reduce the
action space. The readout
$\vq(x_t)$ acts as the policy, the chosen action determines the next state,
and the outcome $R\in\{0,1\}$, which indicates whether the task was completed,
is observed only at the end of the episode. In contrast to the bandit setting,
the feedback therefore refers to the entire sequence rather than to an
individual decision.

The policy gradient of the bandit setting extends to this case. For the
expected outcome $J(\theta)=\E[R]$,
\begin{equation}
\nabla_\theta J
=
\E\Big[\sum_{t}\big(R-b(x_t)\big)\,\nabla_\theta\log q_{a_t}(x_t)\Big],
\label{eq:seq-pg}
\end{equation}
where the baseline $b(x_t)$ plays the same role as in the bandit setting~\cite{williams1992,sutton2018reinforcement}. Since all
actions of an episode receive the same credit, the variance increases with the
length of the episode. Learned baselines, group baselines as in
GRPO~\cite{shao2024grpo} and clipped updates as in PPO~\cite{schulman2017ppo}
and its variants for language models~\cite{ramamurthy2023rl4lms} stabilize
training but leave the optimum unchanged.

However, this optimum is not calibrated. As in the bandit setting, the expected
outcome is maximized by a policy that places all probability on an optimal
action in every state~\cite{sutton2018reinforcement}. In addition, an
individual step has no correct answer of its own, since several actions may
lead to success and the merit of an action depends on the subsequent
decisions. The action probabilities of a policy are therefore not
probabilities of an observable event, and their calibration cannot be
assessed.

Calibration can, however, be defined for a forecast of the outcome. A typed
decision model can answer the Noul question ``will the task be completed?''
at every step, and each step of an episode, paired with the final outcome,
provides a training example $(x_t,R)$. Since the expected value of a strictly
proper scoring rule is optimized by the true probability~\cite{gneiting2007proper},
a forecast trained on these examples with the log loss or the Brier score
converges to the probability of success from $x_t$ under the current policy.
Such a forecast can be evaluated against observed outcomes, can serve as the
baseline in Eq.~\eqref{eq:seq-pg}, and can indicate in deployment when a task
should be referred to a person.

If a reference action is available at every step, for instance from a planner
with access to the full environment, the problem reduces to supervised
learning with the cross-entropy of Eq.~\eqref{eq:ce-loss}. The readout then
estimates agreement with the reference rather than the probability of
success, and it should be trained on the states reached by the model itself,
since errors otherwise compound over the course of an episode~\cite{ross2011reduction}.

The same structure arises when a model samples a reasoning trace before its
answer. The tokens of the trace are decisions whose merit is revealed only
through the final readout, as in reinforcement learning for text generation,
which treats each token as an action~\cite{ramamurthy2023rl4lms}. \citet{gao2026rlcd}
reinforce such traces with a proper score on the answer distribution that
follows them, and report better Brier scores and accuracy than with an
outcome reward on MMLU-Pro~\cite{wang2024mmlupro}, but lower accuracy on a
task that verifies arithmetic solutions. Reinforcement learning can
change the result of supervised training only where some step is not
differentiable, such as sampled reasoning or a downstream utility, or where
the training distribution depends on the policy, as for the states of an
episode.

\subsection{Calibrating decision models}
\label{sec:training-calibration}
\label{sec:calibration}

\subsubsection{Temperature scaling}
\label{sec:calibration-temperature}

\noindent Each of the objectives above produces a readout computed from logits
by Eq.~\eqref{eq:readout}, whose probabilities can be corrected after training
by temperature scaling~\cite{guo2017calibration}. The weights are kept fixed,
and $T$ is chosen to minimize the log loss on a held-out set $\mathcal{H}$.
With full labels,
\begin{equation}
T^{\star}
=
\operatorname*{arg\,min}_{T>0}\;
-\sum_{i\in\mathcal{H}}
\log\big[\softmax(\mathbf{z}_{S,i}/T)\big]_{Y_i}.
\label{eq:temperature-fit}
\end{equation}
A value $T^{\star}>1$ flattens the distribution of an overconfident model.
Since dividing all logits by the same constant preserves their order, the
predicted answer is unchanged. For the binary primitive, an additional offset
also shifts the decision threshold~\cite{platt1999probabilistic}, which
corresponds to the logit-bias correction of \citet{chopra2025howsmall}. Most
public decision models follow this procedure, combining supervised training
with a fitted temperature~\cite{bespoke2026nimble,nandhakishor2026laya}.

Under bandit feedback, the held-out set contains only the given answer $a_i$
and its correctness $r_i$. The temperature is then chosen such that the
probability that the scaled readout $\softmax(\mathbf{z}_{S,i}/T)$ assigns to
the given answer predicts its correctness, that is, it minimizes the binary log
loss of this probability with respect to $r_i$, summed over $\mathcal{H}$.
If $a_i$ is always the top answer, this fit calibrates only the confidence of
the top answer; calibrating the remaining answers requires held-out answers
sampled from $\vq$.
Under delayed feedback, the same loss calibrates a forecast of success, with
the outcomes of held-out episodes as $r_i$.

A temperature corrects the level of the confidence but not its order across
inputs. For two answers, the probability of the top answer is a monotone
function of the difference between the two logits, so a temperature leaves the
ranking of inputs by this probability unchanged. For more answers, it can
change the ranking, in our experiments only slightly
(Table~\ref{tab:exp-calibration}). A fitted
temperature can therefore make the confidence correct on average, but it can
hardly separate confident from
uncertain decisions better than the trained model does, and differences
between easy and hard inputs that training has removed cannot be restored
afterwards. A correctness reward is the relevant case: it drives the readout
of every input toward its top answer (Section~\ref{sec:training-bandit}), so
that at its optimum all inputs receive the same confidence, and language
models fine-tuned with human feedback have been found to report poorly
calibrated probabilities~\cite{tian2023justask}. Two properties of a trained
readout should accordingly be distinguished. Its calibration describes whether
the confidence equals the frequency of correct decisions on average; it is
measured, for instance, by the expected calibration error (ECE), and a temperature
can correct it. Its discrimination describes the ordering of the confidences
rather than their size, namely whether correct decisions mostly receive a
higher confidence than incorrect ones; it is measured, for instance, by the
area under the ROC curve of the confidence for separating correct from
incorrect decisions. Only a readout that discriminates allows its confidence to
be used to decide which decisions to trust. Since a temperature preserves the
ordering of the confidences for two answers and changes it little for more,
the discrimination is determined essentially by the training signal.

\subsubsection{An auxiliary calibration reward for reinforcement learning}
\label{sec:calibration-reward}

\noindent \citet{damani2025beyond} train reasoning models that
select an answer $a$ and state a confidence $c$ with the reward
\begin{equation}
R(a,c)
=
r-(c-r)^{2},
\label{eq:rlcr-reward}
\end{equation}
where $r\in\{0,1\}$ indicates whether the answer $a$ is correct. The reward
combines correctness with a Brier score of the confidence. If $p_a$
denotes the probability that $a$ is correct, the expected reward is
$2cp_a-c^{2}$, which is maximized at $c=p_a$ with value $p_a^{2}$. The reward
is therefore maximized by selecting the most probable answer and reporting
its true probability of being correct. The Brier score is preferable to the
log loss in this construction, because under the log loss the expected reward
$p_a-H(p_a)$, where $H$ is the binary entropy, can be larger for an unlikely
answer than for a likely one, for example for $p_a=0.05$ than for $p_a=0.4$.

The construction relies on the decision $a$ and the confidence $c$ being
separate outputs. If the same readout serves both purposes, $c=q_a$, the
correctness term drives $\vq$ toward the top answer while the calibration
term counteracts this, and the optimum is a compromise rather than a
calibrated distribution: for $\vp=(0.6,0.3,0.1)$, the expected reward is
maximized at $\vq\approx(0.75,0.25,0)$. Since the Brier term compares the
confidence for each input with the outcome for that input, it penalizes a
readout that assigns the same confidence to easy and hard inputs, and it can
therefore be expected to preserve differences between inputs that the
correctness reward alone removes, even where it does not calibrate the
readout. A typed decision model can provide a separate confidence through a
second readout for the Noul question whether the chosen answer is correct,
through a separate head or, in the sequential setting, through a forecast of
success.

\textit{Sequential decisions.} In the sequential setting of
Section~\ref{sec:training-sequential}, the confidence corresponds to the
forecast $c_t$ of success that the model gives at step $t$, and the outcome
$R\in\{0,1\}$ is observed only at the end of the episode. A reward in the style
of Eq.~\eqref{eq:rlcr-reward} adds a Brier term $-(c_t-R)^{2}$ for every step
to the outcome. As a loss for the forecast, this term is suitable, since it
is minimized by the true probability of success. As part of the reward that
trains the actions, however, it is not: the actions would then be rewarded
not only for completing the task but also for reaching states whose outcome
is no longer uncertain. Even a calibrated forecast incurs an
expected penalty of $v(1-v)$ per step, where $v$ is the probability of success
from the current state. The penalty is largest for uncertain outcomes and
vanishes when success or failure is certain, so that the episode reward
favors states whose outcome is already decided.

Consider, for example, an
agent that can either attempt a task with $v=0.3$, whose outcome is revealed
after $H=10$ steps, or abandon it at once. Under the episode reward
$R-\sum_t(c_t-R)^{2}$, attempting the task yields an expected reward of
$0.3-10\cdot0.21=-1.8$, whereas abandoning it yields $0$, so that training
favors abandoning tasks that could be completed. Scaling the term by a constant $\beta>0$ does not remove this bias. Under the
episode reward
\[
R-\beta\sum_{t}(c_t-R)^{2},
\]
attempting the task yields $0.3-2.1\beta$, which falls below the $0$ of
abandoning it for every $\beta>0.3/2.1\approx0.14$. A smaller $\beta$ thus only
shifts the point at which abandoning is preferred, and this point decreases
with the number of steps $H$.

The actions should therefore
be trained on the outcome alone with Eq.~\eqref{eq:seq-pg}, and the forecast
separately, with its own proper score as a supervised loss. This analysis
concerns the objective only. An empirical study of calibration in sequences
of decisions, including the joint training of actions and forecasts, is left
to future work.

Taken together, the analysis makes three predictions for single decisions,
which Section~\ref{sec:experiments} tests. First, a correctness reward
collapses the readout onto its top answer. Second, a temperature fitted after
training restores the calibration of such a readout but not its
discrimination; an auxiliary Brier term in the reward preserves part of the
discrimination. Third, a readout trained on single labels remains confident on
inputs on which human annotators disagree, whatever the training objective.

\section{Experiments}
\label{sec:experiments}

\noindent The calibration of a typed decision model depends on two factors:
the training of the model and the inputs to which it is applied. This section
examines both. Sections~\ref{sec:exp-setup}
to~\ref{sec:exp-chaosnli} test the statements of Section~\ref{sec:training}
for single decisions. We train a small open model on two data sets, Bespoke
Nimble~\cite{bespoke2026nimble} and MNLI~\cite{williams2018mnli}, and compare three training objectives: supervised training
with cross-entropy (Section~\ref{sec:training-supervised}), the correctness
reward under bandit feedback (Section~\ref{sec:training-bandit}), and the
correctness reward with the Brier term of Eq.~\eqref{eq:rlcr-reward}, in
which the readout serves as its own confidence
(Section~\ref{sec:calibration-reward}). For each objective, we evaluate the
trained readout before and after temperature scaling
(Section~\ref{sec:calibration-temperature}) and distinguish its calibration
from its discrimination. Section~\ref{sec:removal} turns to the inputs and
examines whether released decision models that are calibrated on intact text
remain so when the evidence is removed from the input.

\subsection{Training objectives: setup}
\label{sec:exp-setup}

\noindent All experiments fine-tune Qwen3-1.7B~\cite{yang2025qwen3} in its
non-thinking mode, with low-rank adapters (LoRA)~\cite{hu2022lora} of rank 16 on all
attention and feed-forward projections. Each prompt presents the input,
the question and the admissible answers, and each answer is coded by a single
token. The readout of Definition~\ref{def:readout} is then the softmax over
the logits of these answer tokens at the last position of the prompt, and the
remaining tokens of the vocabulary are not used.

We use two data sets. The first is the training data of Bespoke
Nimble~\cite{bespoke2026nimble}, which contains 2{,}676 training and 324
held-out questions with single labels for the Choice, Noul and Score
primitives. Since Nimble separates its training and held-out data by source
family, we form the validation split in the same way from three source
families of the training file (290 questions) and use the held-out file as
the test split. The second data set is MNLI~\cite{williams2018mnli}, in which
each pair of sentences is classified as entailment, neutral or contradiction.
We sample 10{,}000 training pairs from its training set, and 1{,}000
validation and 2{,}000 test pairs from its matched development set. The
1{,}599 development pairs that ChaosNLI~\cite{nie2020chaosnli} annotated with
100 labels each are excluded from these splits and serve as an additional
evaluation set.\footnote{The original download of ChaosNLI is no longer
available. We therefore used a public copy and verified that all of its pairs
occur in the MNLI development set with their original labels.}

Supervised training minimizes the cross-entropy of Eq.~\eqref{eq:ce-loss}.
For bandit training, we simulate bandit feedback from the labels: for each
question, the model samples 64 answers, each answer receives the reward one if
it equals the label and zero otherwise, and no further information is
provided. The policy gradient of Eq.~\eqref{eq:bandit-pg} is estimated with a
leave-one-out baseline~\cite{kool2019buy}. Because the base model assigns
almost no probability to the correct answer of many questions that it answers
incorrectly, sampling from $\vq$ alone would rarely reveal the correct answer.
We therefore add uniform exploration to the policy, as in the EXP3~\cite{auer2002exp3}
algorithm for bandit problems: answers are drawn from the
mixture $(1-\varepsilon)\vq+\varepsilon/K$ with $\varepsilon=0.2$, so that
every answer is sampled with probability at least $\varepsilon/K$. Unlike
$\varepsilon$-greedy exploration, which mixes the uniform distribution with
the top answer, this mixture retains the probabilities of $\vq$. Since the
answers are no longer drawn from $\vq$ itself, each answer is weighted by the
ratio of its probabilities under $\vq$ and under the mixture (importance
sampling), which leaves the expected gradient unchanged. In the configuration
with the Brier term, the reward of Eq.~\eqref{eq:rlcr-reward} with $c=q_a$
depends on the parameters not only through the sampled answer but also through
$q_a$. We use the full gradient of the expected reward: the estimator above,
with the reward of each sampled answer treated as a constant, plus the
derivative of the Brier term with respect to $q_a$, weighted with the same
importance weights. The optimum discussed in
Section~\ref{sec:calibration-reward} refers to this full gradient. All runs use AdamW with a learning rate of
$5\times10^{-5}$, a linear warm-up over the first 10\% of the steps and a
linear decay thereafter, following the training recipe of Nimble. We train
for eight epochs on Nimble and for four epochs on MNLI, and we repeat every
configuration with five random seeds.

For each run, we select the checkpoint of the epoch with the highest
validation accuracy, which bandit feedback also provides, since it is the
mean reward of answering with the top answer, and fit a temperature on the validation split, with
Eq.~\eqref{eq:temperature-fit} for supervised runs. For bandit runs, we
sample eight answers per validation question from the readout and fit the
temperature to their correctness with the binary log loss of
Section~\ref{sec:calibration-temperature}. All metrics are
computed once on the test split. We report the accuracy, the expected
calibration error (ECE)~\cite{naeini2015ece,guo2017calibration} of the
top-answer probability with 15 equal-width bins, the difference between the
mean top-answer probability and the accuracy, and the area under the ROC curve
(AUROC) of the top-answer probability for separating correct from incorrect
answers~\cite{hendrycks2017baseline}. The ECE measures whether the confidence is
correct on average, whereas the AUROC measures whether correct answers receive
a higher confidence than incorrect ones and hence whether the confidence can be
used to decide which answers to trust (Section~\ref{sec:calibration-temperature}).
The discrimination between correct and incorrect answers matters when a
decision is escalated to a stronger model or a person. A predicate that
selects records by $q_{\text{yes}}$ instead requires discrimination between
records for which the property holds and records for which it does not, and
Proposition~\ref{prop:semantic-aggregation} requires calibration of every
answer rather than of the top answer only. Neither of these two properties is
measured by these metrics; Section~\ref{sec:exp-prevalence} tests the
averages to which Proposition~\ref{prop:semantic-aggregation} applies.

\begin{table}[t]
\centering
\caption{Calibration and discrimination of trained readouts on the test
splits, mean over five seeds (standard deviation in small type). A
temperature is fitted on the validation split, from full labels for
supervised training and from bandit feedback alone for the bandit rewards;
it does not change accuracy. ECE: expected calibration error of the
top-answer probability (lower is better). AUROC: separation of correct from
incorrect answers by the top-answer probability (higher is better).}
\label{tab:exp-calibration}
\footnotesize
\setlength{\tabcolsep}{4pt}
\resizebox{\textwidth}{!}{%
\begin{tabular}{llcccccccc}
\toprule
& & \multicolumn{4}{c}{Nimble (324 questions)} & \multicolumn{4}{c}{MNLI (2{,}000 pairs)} \\
\cmidrule(lr){3-6}\cmidrule(lr){7-10}
Training & Temperature fitted from & $T$ & Accuracy & ECE & AUROC & $T$ & Accuracy & ECE & AUROC \\
\midrule
Base model, no training & -- & 1 & 0.392 & 0.545 & -- & 1 & 0.667 & 0.210 & -- \\
\addlinespace
Supervised (cross-entropy) & -- & 1 & 0.567{\tiny\,$\pm$0.146} & 0.182{\tiny\,$\pm$0.077} & 0.74{\tiny\,$\pm$0.07} & 1 & 0.907{\tiny\,$\pm$0.005} & 0.056{\tiny\,$\pm$0.029} & 0.87{\tiny\,$\pm$0.03} \\
 & full labels & 3.6 & 0.567{\tiny\,$\pm$0.146} & 0.114{\tiny\,$\pm$0.041} & 0.77{\tiny\,$\pm$0.08} & 2.0 & 0.907{\tiny\,$\pm$0.005} & 0.030{\tiny\,$\pm$0.013} & 0.88{\tiny\,$\pm$0.02} \\
\addlinespace
Correctness reward & -- & 1 & 0.686{\tiny\,$\pm$0.035} & 0.308{\tiny\,$\pm$0.034} & 0.73{\tiny\,$\pm$0.04} & 1 & 0.897{\tiny\,$\pm$0.006} & 0.102{\tiny\,$\pm$0.007} & 0.76{\tiny\,$\pm$0.02} \\
 & bandit feedback & 21.7 & 0.686{\tiny\,$\pm$0.035} & 0.118{\tiny\,$\pm$0.026} & 0.74{\tiny\,$\pm$0.03} & 8.9 & 0.897{\tiny\,$\pm$0.006} & 0.028{\tiny\,$\pm$0.007} & 0.75{\tiny\,$\pm$0.02} \\
\addlinespace
Correctness + Brier on $q_a$ & -- & 1 & 0.670{\tiny\,$\pm$0.013} & 0.272{\tiny\,$\pm$0.031} & 0.78{\tiny\,$\pm$0.02} & 1 & 0.908{\tiny\,$\pm$0.003} & 0.086{\tiny\,$\pm$0.005} & 0.83{\tiny\,$\pm$0.02} \\
 & bandit feedback & 5.7 & 0.670{\tiny\,$\pm$0.013} & 0.088{\tiny\,$\pm$0.021} & 0.80{\tiny\,$\pm$0.03} & 5.0 & 0.908{\tiny\,$\pm$0.003} & 0.024{\tiny\,$\pm$0.008} & 0.82{\tiny\,$\pm$0.03} \\
\bottomrule
\end{tabular}}
\end{table}

\begin{figure}[t]
\centering
\includegraphics[width=\textwidth]{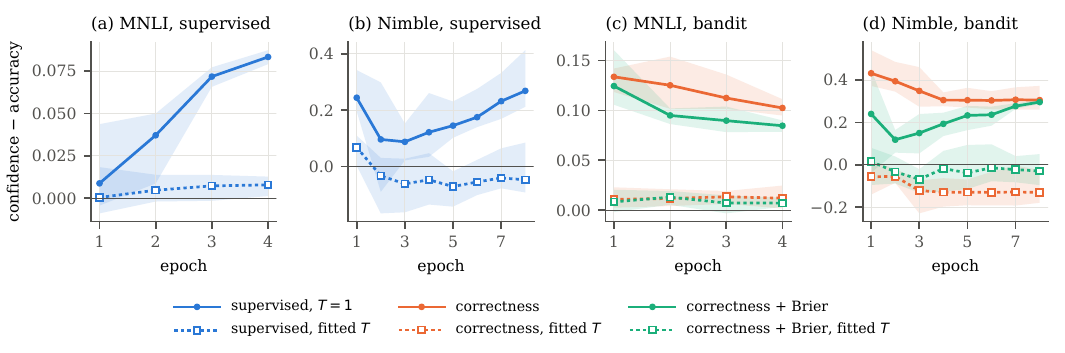}
\caption{Overconfidence during training: mean top-answer probability minus
accuracy on the test split after every epoch, mean over five seeds (bands:
range). (a, b) Supervised training. (c, d) Bandit training with the
correctness reward and with the additional Brier term on $q_a$. Solid lines:
$T=1$. Dotted lines with open markers: temperature fitted on the validation
split after every epoch, from full labels for supervised training and from
bandit feedback for bandit training.}
\label{fig:exp-dynamics}
\end{figure}

\subsection{Training objectives: results}
\label{sec:exp-results}

\noindent\textit{Supervised training.} The readout trained with
Eq.~\eqref{eq:ce-loss} becomes increasingly overconfident as training
proceeds, while its accuracy remains nearly constant
(Fig.~\ref{fig:exp-dynamics}a, b). A temperature fitted on the validation
split removes most of this overconfidence on MNLI. On Nimble, it overcorrects
and leaves the readout slightly underconfident, because the validation
questions, drawn from held-out source families of the training file, are
harder than the test questions; a temperature calibrates the distribution on
which it is fitted. Supervised accuracy on Nimble varies strongly between
seeds.

\textit{Correctness reward.} Bandit training with the correctness reward
alone collapses the readout onto its top answer. Already after the first
epoch, nearly the entire probability mass lies on the top answer, so that the
confidence exceeds the accuracy by a wide margin on both data sets
(Fig.~\ref{fig:exp-dynamics}c, d) and the ECE is the highest of all
configurations (Table~\ref{tab:exp-calibration}). The accuracy is
nevertheless comparable to that of supervised training on MNLI and higher on
Nimble, where supervised training varies strongly between seeds.

\textit{Brier term on the readout.} With the Brier term of
Eq.~\eqref{eq:rlcr-reward} and $c=q_a$, the readout is less overconfident than
with the correctness reward alone but remains overconfident at every epoch
(Fig.~\ref{fig:exp-dynamics}c, d). On Nimble, the reduction is large early in
training and vanishes as training proceeds. The additional term does not
reduce the accuracy. This is consistent with the compromise of
Section~\ref{sec:calibration-reward}, which holds for inputs whose answer is
uncertain. With a single label per training question, the probability that an
answer is correct is one or zero on every training input, and for such inputs
the optimum of the combined reward is again the readout that places all
probability on the label. The Brier term therefore slows the growth of
overconfidence but does not bound it once the training labels are fitted.

\textit{Temperature from bandit feedback.} A temperature fitted from bandit
feedback alone largely restores the calibration of the collapsed readout. After
temperature scaling, the ECE of the correctness reward is comparable to that
of supervised training with a temperature fitted from full labels, and with
the Brier term it is at least as low (Table~\ref{tab:exp-calibration}). This holds after every epoch
(Fig.~\ref{fig:exp-dynamics}c, d). On MNLI, the gap between confidence and
accuracy stays close to zero for both rewards. On Nimble, the temperature
overcorrects, as in supervised training, and leaves the readout
underconfident, more strongly after the correctness reward than with the
Brier term. The
fitted temperatures are large, in accordance with the degree of the collapse,
and considerably smaller with the Brier term, whose readout has collapsed less
(Table~\ref{tab:exp-calibration}).
The temperature does not, however, restore discrimination
(Table~\ref{tab:exp-calibration}). On MNLI, the correctness reward yields a
clearly lower AUROC than supervised training, the Brier term recovers most of
the difference, and temperature scaling leaves all three values unchanged. On
Nimble, the ordering of the three configurations is the same, but the
differences are within the variation between seeds. After the correctness
reward, the confidence is therefore correct on average but distinguishes
poorly between the decisions that are likely to be right and those that are
not, as anticipated in Section~\ref{sec:calibration-temperature}; the Brier
term in the training signal retains most of this distinction. For a semantic
predicate that selects records, which requires discrimination
(Section~\ref{sec:semantic-aggregation}), a readout trained with the
correctness reward is therefore a poor choice even after rescaling. These
experiments measure the calibration of the top answer, which
Proposition~\ref{prop:semantic-aggregation} does not require; whether the
averages of the full distributions are unbiased is tested in
Section~\ref{sec:exp-prevalence}.

\subsection{Calibration on contested inputs}
\label{sec:exp-chaosnli}

\noindent Calibration is a property of a population of inputs: among all
inputs that receive a confidence of $0.8$, the top answer should be correct
in four of five cases. A readout can meet this requirement on one population
and fail it on another. We therefore apply the MNLI readouts, with the
temperatures fitted on the MNLI validation split, to the 1{,}599 pairs of
ChaosNLI. Each of these pairs was labeled by 100 annotators, and the pairs
were selected because the annotators disagree on them. Since the pairs have
no single correct answer, we count each pair once for each of its 100 votes,
so that the same input appears with different labels, and compute the ECE as
in Section~\ref{sec:exp-setup} on the resulting population. The accuracy of
an answer on a pair is then the share of the votes for it.\footnote{Counting the answer of the majority of
the annotators as the correct one leads to the same conclusion.}

On the MNLI test split, every configuration is calibrated after temperature
scaling. On ChaosNLI, the accuracy falls to about one half, whereas the mean
confidence remains above $0.8$, and the ECE is more than ten times larger
than on MNLI for every configuration (Table~\ref{tab:exp-chaosnli}). The
temperature that calibrates the readouts on MNLI thus leaves them strongly
overconfident on contested inputs. The ordering of the configurations follows
the analysis of Section~\ref{sec:training}: the correctness reward is the
most overconfident, and supervised training and the Brier term reduce the
overconfidence without coming close to removing it.

A readout that matched the distribution of the answers for each individual
input would be calibrated on every population, including the contested pairs.
Calibration on a single population does not require this property, since it
is also met by a readout that assigns similar confidences to clear and to
contested inputs, provided that the confidence matches the accuracy on
average. To distinguish the two cases, we group the pairs of ChaosNLI by the
share of the votes for the majority answer and compare the mean confidence
across the groups. From the most contested to the clearest pairs, the share
of the majority answer rises from below one half to above four fifths,
whereas the confidence of every configuration rises by less than $0.07$. The
readouts are thus hardly less confident on the pairs on which people disagree
most, and their calibration on MNLI rests on the mixture of inputs in that
population rather than on an estimate of the uncertainty of each input.

We attribute the flat confidence to the training data rather than to the
objective. All configurations were trained with a single label per pair, from
which disagreement can be learned only indirectly, through similar pairs with
different labels (Section~\ref{sec:training-supervised}), and a temperature,
which rescales the confidence of all inputs alike, cannot lower the
confidence on particular inputs. Training on the votes of the annotators as
soft targets, which is equivalent to training on the same expanded population,
is the corresponding remedy and is not evaluated here. For
semantic predicates, the result implies that a calibration check on typical
records does not establish calibration on records for which the concept is
ambiguous.

\begin{table}[t]
\centering
\caption{Calibration of the MNLI readouts on the MNLI test split and on the
contested pairs of ChaosNLI, mean $\pm$ standard deviation over five seeds,
with the temperatures fitted on the MNLI validation split
(Table~\ref{tab:exp-calibration}). On ChaosNLI, each pair is counted once for
each of its 100 votes, so that the accuracy of an answer on a pair is the
share of the votes for it; the confidence is the mean top-answer
probability. The last four columns give the mean confidence
on the pairs grouped by the share of the votes for the majority answer, from
the most contested to the clearest pairs.}
\label{tab:exp-chaosnli}
\footnotesize
\setlength{\tabcolsep}{4.5pt}
\resizebox{\textwidth}{!}{%
\begin{tabular}{l c c c c c c c c}
\toprule
& MNLI test & \multicolumn{3}{c}{ChaosNLI} & \multicolumn{4}{c}{Confidence by share of the majority answer} \\
\cmidrule(lr){2-2}\cmidrule(lr){3-5}\cmidrule(lr){6-9}
Training & ECE & Accuracy & Confidence & ECE & $<0.5$ & $0.5$--$0.6$ & $0.6$--$0.8$ & $\geq0.8$ \\
\midrule
Supervised (cross-entropy) & $0.030\pm0.013$ & $0.52\pm0.01$ & $0.85\pm0.02$ & $0.33\pm0.02$ & $0.81\pm0.03$ & $0.84\pm0.03$ & $0.85\pm0.02$ & $0.87\pm0.01$ \\
Correctness reward & $0.028\pm0.007$ & $0.52\pm0.01$ & $0.88\pm0.01$ & $0.36\pm0.01$ & $0.87\pm0.01$ & $0.88\pm0.01$ & $0.88\pm0.01$ & $0.89\pm0.01$ \\
Correctness $+$ Brier on $q_a$ & $0.024\pm0.008$ & $0.52\pm0.00$ & $0.85\pm0.01$ & $0.34\pm0.01$ & $0.82\pm0.01$ & $0.85\pm0.01$ & $0.85\pm0.01$ & $0.87\pm0.01$ \\
\midrule
Pairs & 2{,}000 & \multicolumn{3}{c}{1{,}599} & 191 & 413 & 706 & 289 \\
\bottomrule
\end{tabular}}
\end{table}

\subsection{Prevalence estimates}
\label{sec:exp-prevalence}

\noindent Proposition~\ref{prop:semantic-aggregation} states that the mean of a
calibrated readout over a collection of inputs estimates the share of each
answer in that collection. We test this by comparing, for every answer $j$,
the mean of $q_j(x_i)$ over an evaluation set with the share of answer $j$ in
that set (Table~\ref{tab:exp-prevalence}). On ChaosNLI, the share is taken
over the expanded population of Section~\ref{sec:exp-chaosnli} and thus
equals the share of the votes for the answer. On the MNLI test split, all
configurations estimate the shares to within two and a half percentage
points. Temperature scaling, which reduces the ECE substantially
(Table~\ref{tab:exp-calibration}), does not reduce these errors. On ChaosNLI, whose pairs come from the same source but were selected
for the disagreement of the annotators, the errors grow to between ten and
thirteen percentage points, as large as those of a uniform distribution.
Every configuration underestimates the share of entailment, since the
readouts choose entailment less often than the annotators do. The error thus
lies in the choice of the answer and not only in the confidence, and a
temperature, which changes the confidence but not the chosen answer, cannot
remove it: no temperature, even one fitted on ChaosNLI itself, brings the
error below about eight percentage points. An estimate of a share is
therefore only as reliable as the calibration of the readout on the
collection to which it is applied, and calibration on a population does not
carry over to a subpopulation selected by difficulty.

\begin{table}[t]
\centering
\caption{Prevalence error in percentage points, mean $\pm$ standard deviation
over five seeds: the largest absolute difference over the three answers
between the mean of $q_j$ over the evaluation set and the share of answer
$j$, which on MNLI is the share of the labels of the 2{,}000 test pairs and on
ChaosNLI the share of the votes of the annotators on the 1{,}599 pairs. On
MNLI, which is nearly balanced, counting the top answers instead of averaging
the probabilities gives almost the same errors.}
\label{tab:exp-prevalence}
\footnotesize
\setlength{\tabcolsep}{4pt}
\begin{tabular}{l l c c}
\toprule
Training & $T$ & MNLI test & ChaosNLI \\
\midrule
Supervised & $1$ & $1.1\pm0.7$ & $10.3\pm2.6$ \\
 & fitted & $1.6\pm1.2$ & $10.2\pm2.6$ \\
Correctness & $1$ & $2.0\pm1.2$ & $10.8\pm3.0$ \\
 & fitted & $1.5\pm0.7$ & $10.9\pm1.9$ \\
Corr.\ $+$ Brier & $1$ & $2.4\pm0.6$ & $12.2\pm0.6$ \\
 & fitted & $2.5\pm0.7$ & $13.0\pm0.6$ \\
\midrule
Uniform $\vq$ & -- & $3.3$ & $12.9$ \\
\bottomrule
\end{tabular}
\end{table}

\subsection{Confidence without evidence}
\label{sec:removal}

The experiments so far evaluate each readout on inputs that resemble its
training data. A semantic predicate, however, is applied to whatever
collection it is given, and such collections contain records without
evidence. Image classifiers often remain confident on inputs that carry no
information about the class~\cite{hein2019relu}. We test whether typed
decision models do the same when the evidence is removed from a text. For
400 texts each from SST-2~\cite{socher2013sst}, SUBJ~\cite{pang2004subj}
and AG News~\cite{zhang2015agnews}, we replace a growing share of the words by a placeholder, in a fixed random order, and record the accuracy
and the mean confidence of the top answer at each step. We also ask each
question about 13 inputs that contain no evidence at all, such as an empty
string, a row of placeholders or filler text, with the options in every
cyclic order; unlike the redacted texts, these inputs do not preserve the
length of the original. We compare four models built on
Qwen3.5-9B~\cite{qwen2026qwen35}, namely the
post-trained model with the restricted readout of
Definition~\ref{def:readout}, Nimble~\cite{bespoke2026nimble},
Kev~\cite{palmer2026kev} and Clef-Flash~\cite{cloudflare2026clef}, as well
as the 27B versions of Kev and Clef and Jev~\cite{typesafe2026blog}.

All questions are Choice questions. Once the evidence is removed, the input
no longer identifies the label, so on these inputs an answer is correct
exactly as often as its label occurs in the task, and a calibrated model must
report the class prior. Our tasks are balanced, so this is the uniform
answer. For a zero-shot model, which cannot know the prior of the collection
it is applied to, the uniform answer is also the natural default since a model
that assumes another prior is not miscalibrated in general, only on
collections whose prior differs. Yes-or-no questions are not suited to this test,
because for them a confident answer can be correct without evidence: an
empty review does not express a positive opinion, so ``no'' is the right
answer. Most models indeed answer ``no'' both when asked whether an empty
review is positive and when asked whether it is negative
(Section~\ref{sec:open}).

\begin{figure}[t]
\centering
\includegraphics[width=0.56\textwidth]{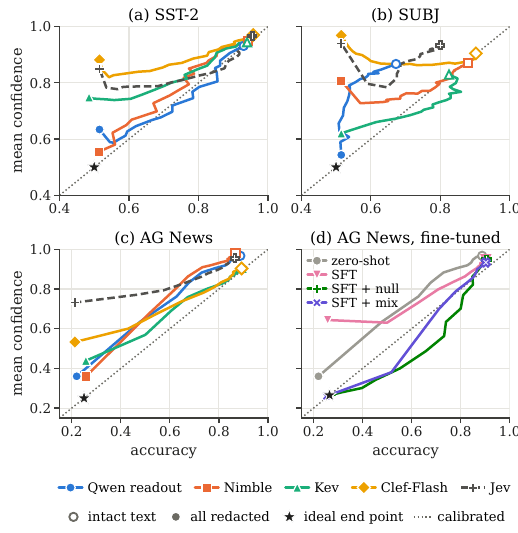}
\caption{Mean confidence of the top answer against accuracy as a growing
share of the words is replaced by a placeholder, from the intact text (open
marker) to the fully redacted text (filled marker). The star marks the
uniform answer at chance accuracy, where a model without evidence should
end; in (d), where the model is trained on the data, it marks the class
prior. Dotted: perfect calibration. (d)~Qwen readout fine-tuned on AG News
on intact articles (SFT), with added records that are nearly fully deleted
and have the class prior as target (null), and with these and partially
deleted records (mix).}
\label{fig:removal}
\end{figure}

Several models keep a strong preference after the evidence is gone.
Clef-Flash stays confident while its accuracy falls to chance, and Clef-Flash
and Jev even become more confident again once the last words are removed;
on SUBJ, so does Nimble (Fig.~\ref{fig:removal}a,b). On the evidence-free
inputs, Jev and both Clef models almost always choose the same label: a
review is ``negative'' and a text is ``objective''. Jev also assigns almost
every empty news article to the same topic. On AG News, confidence falls
together with accuracy but remains above the uniform answer, most clearly
for Jev (Fig.~\ref{fig:removal}c). Nimble comes close to the uniform answer
on the reviews but not on SUBJ.

Good calibration on intact text does not prevent this behavior. On intact
reviews, all models are close to perfectly calibrated (open markers in
Fig.~\ref{fig:removal}a), but without evidence they differ widely, and a
temperature fitted on intact text (for Jev, on the logarithms of the
probabilities returned by its interface) does not bring their confidence down to
the uniform answer. A larger model does not help either: Clef-27B stays as
confident as Clef-Flash, and Kev-27B comes close to the uniform answer on
the reviews but not on SUBJ.

The behavior depends on the training data (Fig.~\ref{fig:removal}d). We
fine-tune the Qwen readout with low-rank adapters of rank 16 on 4{,}000 AG
News articles for two epochs, with one seed. After fine-tuning on intact
articles, the readout is more confident without evidence than before, and a
temperature fitted on intact data does not change this. If we turn a quarter
of the training records into records in which 90 to 100\% of the words are
deleted and the class prior is the target, the confidence on fully redacted
text drops to the prior, although training only deletes words and never
replaces them by a placeholder. The model then becomes underconfident,
however, on texts that still contain evidence. If we turn a further quarter
into records with up to 80\% of the words deleted that keep their label, the
model stays close to calibrated over the whole sweep.

For a semantic predicate, this behavior biases the estimate of
Proposition~\ref{prop:semantic-aggregation} on collections that contain
records without evidence, such as empty fields or off-topic texts. If a fifth
of the reviews in a balanced collection are empty and a model calls every
empty review negative, the estimated share of negative reviews rises from one
half toward 0.6, although the model is close to calibrated on every intact
review.

\subsection{Outlook}
\label{sec:exp-outlook}

\noindent The experiments leave several directions open. Training on the votes of the annotators as soft targets would show whether the failure on ChaosNLI is caused by the single labels. A separate readout for the confidence, trained with a proper score on whether the chosen answer is correct, would decouple the confidence from the choice of the answer. A readout that collects the probability of every form of an answer, instead of a single token per answer, would show how much of the miscalibration comes from probability that the restricted readout ignores. Finally, the training objectives for sequences of decisions in Section~\ref{sec:training-sequential} remain to be tested.

\section{Probabilistic Semantic Predicates in Practice}
\label{sec:predicates}

\noindent The results of Section~\ref{sec:experiments} turn the condition of Proposition~\ref{prop:semantic-aggregation} into requirements for practice. The predicate must be calibrated on the collection to which it is applied, including records that carry no evidence, since calibration on intact text does not carry over to them (Section~\ref{sec:removal}) and a temperature fitted on other sources can overcorrect (Section~\ref{sec:exp-results}). For an estimated share, what matters is the calibration of every answer rather than that of the top answer, which the ECE of Section~\ref{sec:exp-setup} measures; a temperature that lowered this ECE substantially did not reduce the error of the estimated shares (Section~\ref{sec:exp-prevalence}). Where the concept is ambiguous, the predicate must be trained on targets that retain the disagreement, since in our experiments predicates trained on single labels were hardly less certain on contested than on clear records (Section~\ref{sec:exp-chaosnli}) and misestimated the shares of the answers on such records by as much as a uniform distribution (Section~\ref{sec:exp-prevalence}). Where it selects records rather than estimating averages, its discrimination must be reported along with its calibration and it should not be trained with a correctness reward alone, whose loss of discrimination no temperature restores (Section~\ref{sec:exp-results}). Finally, every value must carry its lineage key (Section~\ref{sec:semantic-measurements}).

\subsection{Two domains}
\textit{Data mining.} As columns computed from natural-language concepts, semantic variables can serve as labeling functions for weak supervision~\cite{ratner2017snorkel}, as candidate features in feature engineering with language models~\cite{hollmann2023caafe} and as variables for clustering, association mining and anomaly detection at the level of concepts rather than words. In exploratory analysis, a semantic column can be created, tested and discarded at little cost.

\textit{Medicine.} Clinical natural language processing has long derived phenotypes from notes~\cite{savova2010ctakes,agrawal2022clinical}. Predicates make such variables cheap to define, which opens uses such as prescreening for clinical trials, the detection of pharmacovigilance signals across notes, the search for candidates with rare multisystem disorders, and the monitoring of care processes, for example for results that were not acted upon. In all of these, a predicate surfaces cases for people to review and does not make clinical decisions: a detected signal is not a clinical conclusion. A medical semantic variable therefore needs validation comparable to that of a laboratory test, with sensitivity, specificity, calibration, validation in subgroups and at external sites, and monitoring over its lifecycle~\cite{fda2021gmlp}.

\subsection{The new bottleneck}
When a semantic variable costs little to create, the bottleneck moves from whether a concept can be extracted to whether it is well defined, reliably measured and scientifically useful. Beyond construct validity (Section~\ref{sec:semantic-measurements}) and the requirements above, three problems arise when such variables are used in analysis. First, screening many variables invites false discoveries. Testing $p$ variables at level $\alpha$ yields about $p\alpha$ of them when no effect exists, for example about 25 of 500 at level 0.05, which calls for control of the false discovery rate~\cite{benjamini1995fdr} and replication on held-out data. Second, a variable used to predict an event at time $t$ must be computed only from data available at $t$, or it leaks the outcome. Third, downstream estimates must account for the errors of the measurements~\cite{carroll2006measurement,angelopoulos2023ppi,egami2023dsl}. Prediction-powered inference~\cite{angelopoulos2023ppi}, for instance, corrects the mean of Eq.~\eqref{eq:semantic-aggregate-binary} by the average error on a small labeled sample from the same collection, which removes its bias without requiring calibration.
\section{Open Problems}
\label{sec:open}

\subsection{What the probabilities mean}
\textit{No answer for missing evidence.} A typed question puts all probability on the declared answers, even when the state contains no evidence for any of them. The restricted readout then reports a preference among answers the model has no basis to choose between. The allowed-set mass $Z$ of Definition~\ref{def:allowed-mass} measures how much of the unrestricted distribution falls on the declared answers, and some open models add an explicit unknown answer~\cite{garg2026imajev}. Consistency checks for financial reports have been formalized in the same way: a check returns \textsf{undecidable} when the evidence available at audit time contains nothing against which the statement can be checked, whereas a checker abstains when its confidence is too low~\cite{sifa2026regimes}. Section~\ref{sec:removal} shows that several released models remain confident when the evidence is removed. It is open under which conditions either of these signals reliably indicates missing evidence, and how a model that does not know the class prior of a collection should answer without evidence.

\textit{Which calibration.} Calibration can refer to the probability of the top answer, to the full distribution over answers, or to each answer on its own, and the three can disagree. Reported results for the commercial model differ between question types~\cite{deusser2026jevbench}, and the confidence value it returns describes the shape of the distribution rather than the probability of being correct~\cite{typesafe2026docs}. Which notion a given use requires, and how it should be reported, has not been settled.

\textit{Coherence across questions.} Questions about the same state are answered independently. Nothing ensures that the probabilities of a statement and of its negation sum to one, or that a Choice agrees with the corresponding yes-or-no questions, and first measurements find deviations~\cite{li2026axioms}. Which notion of joint calibration can be checked from outside a closed model is open.

\textit{Calibration for a new question.} A benchmark measures calibration on its own questions. A developer who writes a new question, for example whether a refund request is fraudulent, with the answers defined in their own words, learns little from that measurement about their own question. In addition, the answers of Jev and of several open typed decision models have been shown to depend more on the names of the options than on the definitions attached to them~\cite{sun2026typesafe,azizi2026labels}, so the model may in effect answer a different question than the one the developer defined. No procedure is known that lets a developer check calibration for a new question from a small number of labeled examples.

\textit{Other forms of an answer.} The restricted readout only looks at the tokens of the declared answers. A language model, however, can put probability on other ways of writing the same answer, such as a different capitalization or a synonym, and on tokens that belong to none of the answers~\cite{holtzman2021surface}. The leakage mass $L$ of Definition~\ref{def:allowed-mass} tells how much probability lies outside the declared tokens, but not to which answer it belongs. If one answer loses more probability in this way than another, the readout misrepresents what the model prefers. The effect of this on calibration has not been measured.

\subsection{Training}
\textit{Where the targets come from.} Some open models are trained on soft targets produced by other language models~\cite{garg2026imajev}. TypeSafe evaluates Jev in a similar way: its workflow evaluations use no ground-truth labels and score each model by how closely it matches the average probabilities of two frontier models~\cite{typesafe2026blog}. Such a score measures how well a model reproduces the reference models, not whether its answers are correct or its probabilities calibrated. If the reference models are miscalibrated, a model that matches them closely inherits their errors. The distance between such reference probabilities and the observed frequencies of the answers is rarely measured.

\subsection{Deployment}
\textit{Thresholds.} Most uses act on a probability by comparing it with a threshold: a request is accepted, blocked or passed on depending on which side of the threshold its probability falls. Two questions arise for every such use. How should the threshold be chosen from a limited number of labeled cases? And how should decisions close to the threshold be handled, where a small change to the input moves the probability across it and reverses the action~\cite{xu2026jevout}?

\textit{Agents.} In agentic deployments, typed decision models can make the decisions that have a fixed set of possible answers, for example whether a tool call needs the approval of a person, whether a workflow should pause, or which element of a web page to click next~\cite{typesafe2026docs}. Two questions are specific to this setting. How does the calibration of single decisions relate to the reliability of a task that involves hundreds of them? And how reliable is such a decision when its state contains untrusted text, given that injected instructions can shift its probabilities~\cite{wu2026hijacking}? First evaluations of Jev as a step-by-step policy find informative probabilities where the best action follows from the visible state, as in Blackjack, but overconfident ones where success depends on keeping track of the episode~\cite{deusser2026jevbench}.

\textit{Cascades and routers.} In a cascade or a router, the confidence of the model decides which inputs it handles itself and which go to a larger model or a person~\cite{viola2001cascade,chen2023frugalgpt,ding2024hybrid,ong2024routellm,li2026jevjudge}. This works only if the confidence is reliable on the inputs where the decision is hard, and when that holds is open.

\textit{Judges for post-training.} Rubric-based post-training needs one judgment per criterion and response~\cite{gunjal2025rubrics,viswanathan2025checklists}, which makes cheap judges attractive. In one comparison, Jev and LLM judges erred alike on ordinal criteria, agreeing more with each other than with human labels~\cite{rao2026rubric}. The size and bias of their errors, and hence their suitability as a training reward, have not been established.

\subsection{Gaps in the current evidence}
Several claims made for typed decision models are stated without the evidence that would support them. A schema guarantees that every answer is valid, not that it is correct, so it does not rule out hallucination in the usual sense. Calibration is claimed without reliability diagrams or a stated calibration metric. Reinforcement-learning objectives are credited with calibration without a comparison to supervised training on the same targets. Benchmarks report accuracy alone for systems whose main output is a probability. Section~\ref{sec:experiments} bears on the third claim for single decisions: a correctness reward alone does not yield calibrated probabilities, and a fitted temperature largely restores their calibration but not their discrimination. The other claims can be tested with standard methods as well.

\section{Conclusion}
\label{sec:conclusion}

Typed decision models return a probability over declared answers, and this probability, not the answer, is what makes them useful as probabilistic semantic predicates: averaged over a collection, it estimates how often a concept holds, provided that it is calibrated on that collection. The readout of most of these models is the next-token distribution conditioned on the declared answers and was used long before these models. Whether its probabilities can be trusted therefore depends on training and on the inputs to which the model is applied. A correctness reward collapses the readout, and a fitted temperature largely restores its calibration but not its discrimination. Trained on single labels, the readout was hardly less certain on contested than on clear inputs, and released models stay confident on inputs without evidence, although they are well calibrated on intact text. Treating a typed decision as a measurement accordingly requires what any measurement requires: validation on the population to which it is applied, a record of how it was produced, and a statement of what it does not capture.

\section*{Acknowledgments}

This research has been partially funded by the Federal Ministry of Research, Technology and Space of Germany and the state of North-Rhine Westphalia as part of the Lamarr-Institute for Machine Learning and Artificial Intelligence.

\bibliographystyle{unsrtnat}
\bibliography{bib}

\end{document}